\documentclass[conference]{IEEEtran}
\IEEEoverridecommandlockouts

\usepackage{cite}
\usepackage{amsmath,amssymb,amsfonts}
\usepackage{algorithmic}
\usepackage{graphicx}
\usepackage{textcomp}
\usepackage{xcolor}
\usepackage{comment}
\usepackage{multirow}
\usepackage[hidelinks]{hyperref}
\def\BibTeX{{\rm B\kern-.05em{\sc i\kern-.025em b}\kern-.08em
    T\kern-.1667em\lower.7ex\hbox{E}\kern-.125emX}}

\newcommand{\IEEEArxivNotice}{%
  \begingroup\renewcommand{\thefootnote}{}%
  \footnotetext{\footnotesize
  \textcopyright\ 2026 IEEE. Personal use of this material is permitted.
  Permission from IEEE must be obtained for all other uses, in any current or
  future media, including reprinting/republishing this material for advertising
  or promotional purposes, creating new collective works, for resale or
  redistribution to servers or lists, or reuse of any copyrighted component
  of this work in other works.\par
  This is the author-accepted version of the paper published in the
  2026 IEEE 9th International Conference on Multimedia Information Processing
  and Retrieval (MIPR). Published version:
  \href{https://ieeexplore.ieee.org/abstract/document/11716257}{IEEE Xplore (document 11716257)}.\par
  DOI: \href{https://doi.ieeecomputersociety.org/10.1109/MIPR70517.2026.00051}{10.1109/MIPR70517.2026.00051}.
  }%
  \endgroup%
}
    
\begin{document}

\title{Anchor Tracking and Prediction with Triplane Channel-to-Spatial Mapping for Dynamic Gaussian Splatting Compression\\
}

\author{\IEEEauthorblockN{Birendra Kathariya$^{\dagger}$, Tsung-Wei Huang$^{\dagger}$, Dae Yeol Lee$^{\dagger}$, Fangjun Pu, \\ Guan-Ming Su, Peng Yin, {Gary J. Sullivan}\thanks{$^{\dagger}$ Authors with equal contributions.}}
\IEEEauthorblockA{
\textit{Dolby Laboratories, Inc., USA}\\
\{birendra.kathariya, tsung-wei.huang, daeyeol.lee, fangjun.pu\}@dolby.com \\
\{guanming.su, pyin, gary.sullivan\}@dolby.com} \\
}

\maketitle
\IEEEArxivNotice
\begin{abstract}
Triplane-based solutions have emerged to model 3D Gaussian Splatting (3DGS) scenes while emphasizing compactness for practical, real-world deployment. However, existing solutions lack a mechanism to effectively capture temporal motion dynamics in a scene. To address this limitations, we introduce three key contributions: (1) We propose anchor moving which allows the positions of a sparse set of anchors to be adapted based on temporal motion in the scene; (2) We further propose a position prediction scheme to exploit temporal redundancy, improving the compression efficiency of anchor points; and (3) We propose a pixel-shuffle strategy when packing triplane features into YUV video format, better leveraging spatial and temporal correlations for improved 2D video coding performance. These contributions are implemented in a baseline framework, Triplane-Video based Gaussian Splatting (TVGS). The evaluations on various dynamic 3D sequences demonstrate that our approach achieves significant Bjøntegaard Delta (BD) bitrate savings over the original TVGS baseline, while also outperforming other prior methods.
\end{abstract}


\section{Introduction}
\label{sec:intro}

3D Gaussian Splatting (3DGS)~\cite{3DGS} has emerged as a promising technique for modeling volumetric scenes. Unlike traditional neural radiance fields (NeRF)~\cite{mildenhall2021nerf}, which rely on extensive per-ray sampling, 3DGS represents scenes using explicit 3D Gaussian primitives that can be efficiently rendered via rasterization. This explicit formulation significantly improves rendering speed while maintaining high visual fidelity. Extending 3DGS to dynamic scenes has also garnered considerable attention. Several approaches~\cite{luiten2023dynamic, Yang_2024_CVPR, li2024spacetime, wu20244d} introduce deformation fields to model temporal changes, while others employ per-frame Gaussian sets. Recently, structured methods such as Scaffold-GS~\cite{sgs} have proposed anchor-based representations to enhance both rendering efficiency and model compactness. On the compression front, works like HAC~\cite{chen2024hac}, C3DGS~\cite{Niedermayr_2024_CVPR}, and CSTG~\cite{cstg} have introduced entropy coding and quantization strategies to reduce model size. Other approaches~\cite{lee2025compression3dgaussiansplatting, tvgs_icnc2026, Lee_2026_CVPR_CR} adopt feature-plane-based solutions, using triplanes and MLPs to generate neural 3D Gaussians from a sparse set of points. These methods treat triplane features as images or video, leveraging standard 2D video codecs for compression, offering a practical pathway for real-world deployment.

Existing dynamic 3DGS approaches often result in prohibitively large model sizes, limiting their applicability in bandwidth-constrained scenarios. While compression-oriented methods have shown promising efficiency, several challenges remain, particularly in modeling temporal motion and further optimizing compression performance. In this work, we simultaneously address the challenges of dynamic motion modeling and representation compactness in 3DGS through three key contributions: 
\begin{enumerate}
\item \textbf{Anchor moving}: We introduce a mechanism that allows the positions of a sparse set of anchors to be adapted based on temporal motion in the scene. 
\item \textbf{Anchor prediction}: We propose a temporal prediction scheme that exploits redundancy between consecutive anchor point sets for efficient anchor point transmission. 
\item \textbf{Pixel-shuffle based feature packing}: We develop an improved feature plane packing based on ``pixel-shuffle" strategy, yielding additional bitrate savings by better leveraging spatial and temporal correlations in 2D video coding. 
\end{enumerate}

It is worth noting that ``Anchor Moving'' can be integrated with any feature-plane-based solution, such as \cite{lee2025compression3dgaussiansplatting} and \cite{tvgs_icnc2026}. In this work, we adopt Triplane-Video Gaussian Splatting (TVGS)~\cite{tvgs_icnc2026} as our baseline, as it allows us to incorporate our key contributions into a unified framework and systematically evaluate their effectiveness. Furthermore, several follow-up works have extended TVGS to various downstream tasks, including converting physically based rendering (PBR) mesh assets into a relightable triplane-based 3D Gaussian Splatting (3DGS) representation \cite{Lee_2026_CVPR_RL}, and controllable articulated-object modeling \cite{Cai_2026_CVPR}. In the following section, we first provide a brief overview of the TVGS framework, followed by a detailed presentation of our proposed improvements.


\begin{figure*}[t]
\centering
\includegraphics[width=1\textwidth]{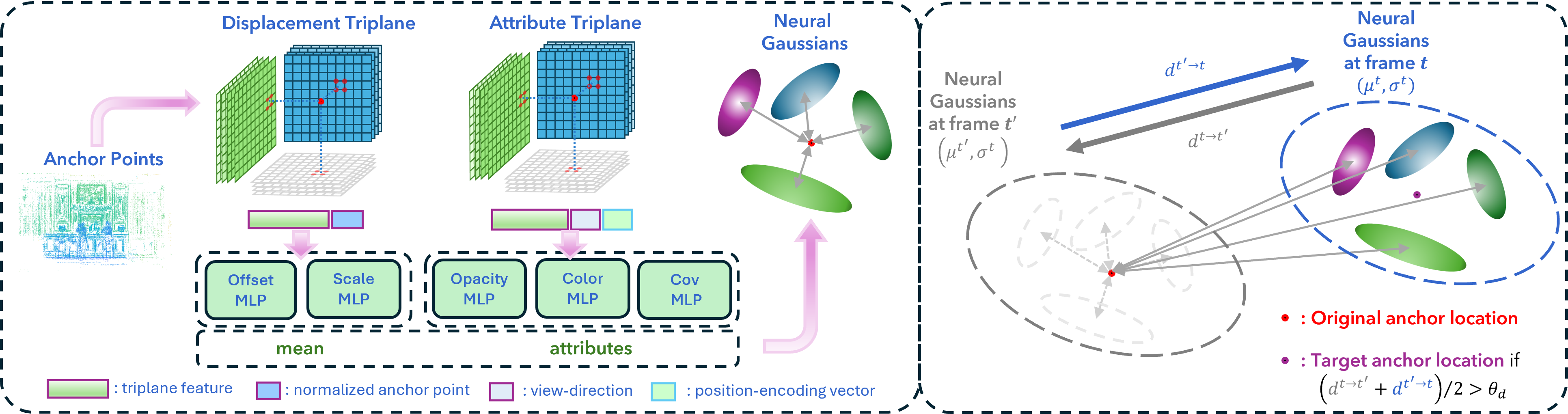}
\caption{\label{fig:tvgs_overview} (left) Triplane-video based 3DGS (TVGS) framework. (right) Anchor moving allows the dangling anchors to move to better locations that are consistent with current geometry.}
\end{figure*}

\section{Triplane-Video Based 3D Gaussian Splatting (TVGS)}
\label{sec:tvgs}

\subsection{Fundamentals}
\label{ssec:subfundtvgs}
TVGS \cite{tvgs_icnc2026}, as shown in Fig. \ref{fig:tvgs_overview} (left), consists of three sets of parameters per time stamp: (1) a set of anchor points,  $ A = x_v \in \mathbb{R}^3 | v \in [1, N_t] $, (2) two triplanes: displacement-triplane $M^d$ and attribute-triplane $M^a$, and (3) five MLPs. The 3D coordinates $x_v \in A$ are voxelized at precision of voxel-size $\epsilon$. A triplane consists of three feature planes i.e. $M^d = \{ M_{XY}^d, M_{YZ}^d, M_{XZ}^d\}$ and $M^a = \{ M_{XY}^a, M_{YZ}^a, M_{XZ}^a\}$ with dimension $c \times h \times w$ where $c$, $h$ and $w$ are channel-size, height and width, respectively. MLPs are 2-layer neural-network with hidden-size of $32$.

The normalized anchor points, $\hat{A} = \{\hat{a} \mid -1 \leq \hat{a} \leq 1\}$
are projected onto the three sides of a triplane and bi-linearly interpolated features from each sides are concatenated to form a final feature for each anchor point. Say, $f^{d}_v$ and $f^{a}_v$ are the final features of anchor points, $A$, gathered from triplanes $M^d$ and $M^a$, respectively. Among five MLPs, offset MLP $\Phi_o$, and scale MLP $\Phi_s$, take $cat(f^{d}_v, \hat{A})$ as an input to predict $N_k$ offsets $o_{v, k} \in \mathbb{R}^3$, and scaling parameters $s_v = \{l_v, m_v\} \in \mathbb{R}^6$ per anchor point where $k \in [1, N_k]$. Here, $cat(\cdot)$ is a concatenation operation. Likewise, color MLP $\Phi_c$, opacity MLP $\Phi_{\alpha}$ and covariance MLP $\Phi_{cov}$ take $cat(f^{d}_v, \vec{d}_{vc})$ as an input and predict $N_k$ neural Gaussians attributes parameters like color $c_{v, k} \in \mathbb{R}^3$, opacity $\alpha_{v, k} \in \mathbb{R}^1$ and covariance (scale and quaternion) parameter $cov_{v, k} = \{s_{v, k}, q_{v, k}\} \in \mathbb{R}^7$ per anchor point. Here, $\vec{d}_{vc}$ is a relative camera view-direction between camera and anchor point $x_v$. These MLPs can optionally take \textit{sine-cosine} position-encoding (PE), $pe_v \in \mathbb{R}^{6\times f}$, of anchor points where $f=1$ is frequency. Finally, the mean of a neural Gaussians and scale is computed as $\mu_{v, k} = x_v + o_{v, k} \times l_v$, and $S_{v, k} = s_{v, k} \times m_v$ per anchor point and the Gaussian attributes are assigned to each mean values. 

\subsection{Compactness}
\label{ssec:subcompacttvgs}

TVGS is designed to model long dynamic 3D scenes while promoting a compact representation. The $T$ frames are divided into segments of $T_P$ frames, each forming an Anchor Refresh Period (ARP), where anchor points and MLPs are refreshed only at the beginning frame. At the first frame of each ARP, triplanes and MLPs are initialized from scratch and optimized for 30k iterations; for the remaining $T_P-1$ frames, only triplanes are updated (re-initialized from the prior frame and optimized for 10k iterations). Anchor points for the first frame of each ARP are initially generated by optimizing Scaffold-GS \cite{sgs} on COLMAP data for 15k iterations. Final anchors are formed by combining points from the current, previous, and future ARPs within an overlapped-sliding window $\omega = 2 \times S_{ARP} + 1$, then sorted by Morton order and subsampled every third point. This sparse set $A$ remains fixed throughout the ARP during training. Rate-distortion (RD) loss with entropy supervision is applied to minimize the bit-cost of triplane features.

After training, anchors are compressed following octree \cite{Graziosi2020AnOO} coding, while MLP parameters are quantized and further compressed with arithmetic coding (AC) \cite{said2023introductionarithmeticcoding} or Lempel–Ziv–Markov chain Algorithm (LZMA) \cite{Salomon:2007:DCC}) coding. Triplane feature are quantized and packed side-by-side into the luma channel (Y) of a 10-bit YUV 4:2:0 video. The resulting video is compressed using standard 2D codecs such as High Efficiency Video Coding (HEVC) \cite{6316136} or Versatile Video Coding (VVC) \cite{9503377}.

\begin{figure*}[t]
\centering
\includegraphics[width=1\textwidth]{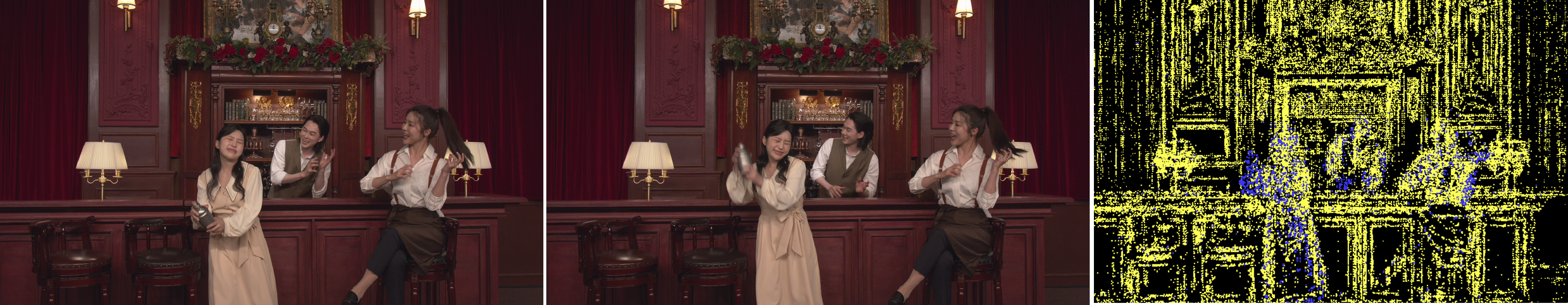}
\caption{\label{fig:anchormov_vis} Visualization of anchor displacement via ``Anchor Moving'' strategy on \textit{bartender} sequence. (left) $58^{th}$ frame. (middle) $62^{nd}$ frame. (right) static ({\color{yellow!70!black} yellow}) and displaced ({\color{blue} blue}) anchor points.}
\end{figure*}


\section{Anchor Moving}
\label{sec:ancmovtvgs}
In the baseline TVGS, motion within an ARP segment is compensated by offsets $o_{v,k}$; however, these offsets are insufficient for handling large motions. To address this limitation, the improved TVGS introduces an ``Anchor Moving'' strategy. The core idea is to reposition anchor points at a fixed frame interval, referred to as the ``Anchor Moving Period (AMP)'', when their associated neural Gaussians have deviated significantly from their initial locations, as illustrated in Fig. \ref{fig:tvgs_overview}(right). These anchor points are displaced to positions that are better aligned with the 3D scene geometry of the current frame. Anchor points exhibiting minimal motion, however, remain fixed, as small displacements can be effectively modeled by the triplanes and MLPs through the offsets $o_{v,k}$. The anchor displacement is depicted in Fig. \ref{fig:anchormov_vis}. As shown in the Fig., only a small subset of anchor points associated with moving regions are displaced, while the majority remain static.

\begin{figure}[t]
\centering
\includegraphics[width=0.42\textwidth]{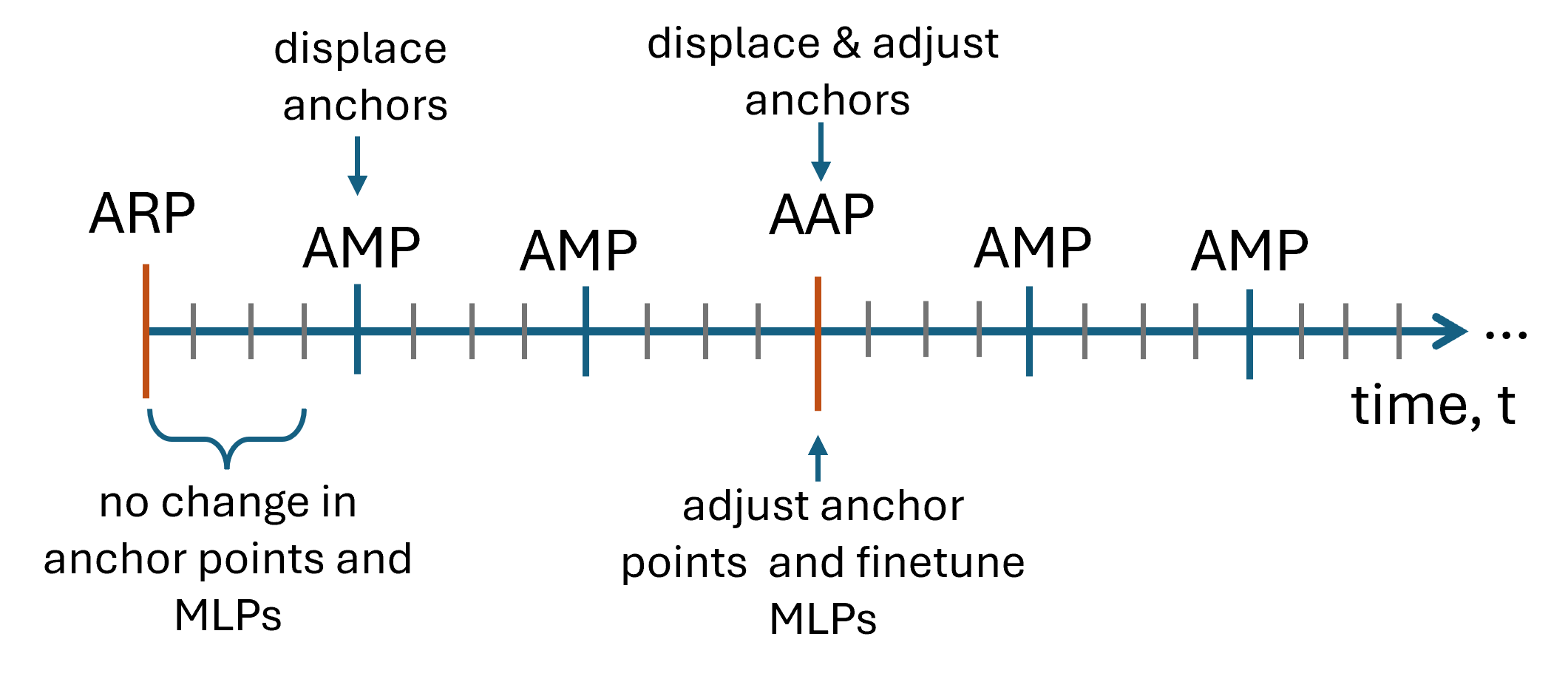}
\caption{\label{fig:tvgs_periods} Depiction of anchor refresh-period (ARP) and anchor moving period (AMP) and anchor adjustment period (AAP) defined in improved TVGS. In this example, AMP is set to 4 and AAP to 12.}
\end{figure}

Every frame interval of AMP, anchor points are displaced via ``Anchor Moving'' strategy as depicted in Fig. \ref{fig:tvgs_periods}. With the improved TVGS, we also define an ``Anchor Adjustment Period (AAP)'' to adjust anchor points based on scene complexity, such as the appearance or disappearance of scene objects. During the AAP frame interval, the anchor points first undergo displacement via ``Anchor Moving'' strategy, followed by anchor densification and pruning to refine the anchor points. The MLPs are also fine-tuned during this adjustment period. Note that, with the improved TVGS approach, there is only one ARP segment, as only the first frame of the sequence is initialized from the anchor points trained with Scaffold-GS.

\subsection{Motion Estimation}
\label{sec:ancmotest}

To estimate scene motion at frame $t$, we initialize the model from the previous frame $t'$ and finetune the triplanes to allow neural Gaussians to follow the scene's dynamic elements. Simultaneously, we track the initial positions of anchor points and their neural Gaussians when they are first introduced. We define the divergence of the distribution of neural Gaussians of the $v$-th anchor from frame $t'$ to $t$ and $t$ to $t'$ as:

\begin{equation}
d_{v,t'{\rightarrow}t} = \left\|{\mu^{t'} - \mu^{t} \over \text{max}(\sigma^t, \epsilon)}\right\| 
,\qquad 
d_{v,t{\rightarrow}t'} = \left\|{\mu^{t} - \mu^{t'} \over \text{max}(\sigma^{t'}, \epsilon)}\right\|
\end{equation}

\noindent where $\mu^t=\text{mean}_\alpha(\{o_{v,k}^{t}\}_{k=0}^{N_k-1})$ and $\sigma^t=\text{std}_\alpha(\{o_{v,k}^{t}\}_{k=0}^{N_k-1})$ are the mean and standard deviation of the predicted offsets of neural Gaussians at frame $t$ after finetuning, respectively, weighted by each neural Gaussian's opacity $\alpha_{v, k}$, and $\epsilon$ is a regularization constant. Similarly, $\mu^{t'}=\text{mean}_\alpha(\{o_{v,k}^{t'}\}_{k=0}^{N_k-1})$ and $\sigma^{t'}=\text{std}_\alpha(\{o_{v,k}^{t'}\}_{k=0}^{N_k-1})$ at time $t'$ i.e. before finetuning. Then, the movement of each anchor is calculated as the symmetrized divergence, i.e., $d_v = {(d_{v,t{\rightarrow}t'} + d_{v,t'{\rightarrow}t})/2}$.

\noindent \textbf{Dangling Anchors:} If $d_v$ is larger than a threshold $\theta_d=6$, we classify the anchor $x_v$ as the dangling anchor and move it to a better location that aligns with the current geometry of the scene, as shown in Fig \ref{fig:tvgs_overview}(right).

\subsection{Moving Dangling Anchors}
\label{sec:ancmoving}
Given a dangling anchor $ x_v $, we first compute its target location as follow:
\begin{equation}
x_v' = \epsilon \times round({x_v + \mu^t \over \epsilon} + 0.5)
\end{equation}

\noindent \textbf{Gradient Sampling:} Directly relocating a dangling anchor to its target location may disrupt existing nearby well-optimized anchors in static or low-motion regions, particularly when the displaced anchor comes to share triplane grid features with its neighbors. A better approach is to relocate the anchor to a nearby position with minimal interference. Specifically, locations on the triplane that are heavily utilized by existing anchors are more critical to the current model and should be avoided to preserve stability.

Therefore, we define an importance score to each triplane grid entry to quantify how much a new anchor would interfere with existing anchors. A higher importance score indicates greater impact on the rendered image and suggests that the location should be avoided for placing new anchors. The score at triplane grid entry $(m,i,j)$ is defined as the sensitivity of the rendered image $I$ with pixel location $(u, v)$ to the change in the triplane feature:

\begin{equation}\label{importance2}
g_{\rho}(m,i,j) = {1 \over N_{train}}\sum_{n=0}^{N_{train}-1} |{\partial\sum_{u,v}I(u,v) \over \partial M_{\rho}(m,i,j)}|
\end{equation}

\noindent where $\rho \in \{XY, YZ, XZ\}$ planes, $N_{train}$ is number of training images and $m$ \& $(i, j)$ indicates channel and 2D grid entry of a triplane feature, respectively. Given the projected coordinates of $x_v$ onto the triplane as $(m, i, j)$, its importance score is defined as the L2 norm of the importance scores aggregated from all three feature planes of the both triplanes:

\begin{align}
s(x_v') &= ||[g^d(i,j,k),\, g^a(i,j,k)]||_2 \label{eq:score} \\[6pt]
g^a(m,i,j) &= \big[ [g^a_{XY}(m,i,j)]_{m=0}^{c-1},\,
              [g^a_{YZ}(m,j,k)]_{m=0}^{c-1},\, \notag \\
            &\phantom{{}= \big[}
              [g^a_{XZ}(m,i,k)]_{m=0}^{c-1} \big] \notag \\[6pt]
g^d(m,i,j) &= \big[ [g^d_{XY}(m,i,j)]_{m=0}^{c-1},\,
              [g^d_{YZ}(m,j,k)]_{m=0}^{c-1},\, \notag \\
            &\phantom{{}= \big[}
              [g^d_{XZ}(m,i,k)]_{m=0}^{c-1} \big]
\end{align}

Please note that, given a target location $x_v'$, we compute importance scores in a local 3D neighborhood of $Q=1$. Then we define sampling probabilities as, $p(x_v') \propto 1 / (s(x_v') + \epsilon_s)$, and select the entry with the highest sampling probability as an updated location $x_v^*$ for the dangling anchor $x_v'$.

\noindent \textbf{Adaptive Learning Rate:} As dangling anchors are relocated, the model must adapt the corresponding triplane features while preserving well-trained features at other locations, particularly those associated with static and low-motion regions. To balance this, we apply a higher learning rate to triplane entries corresponding to newly moved anchors, accelerating their convergence without disrupting established features.


\begin{figure*}[t]
\centering
\includegraphics[width=0.95\textwidth]{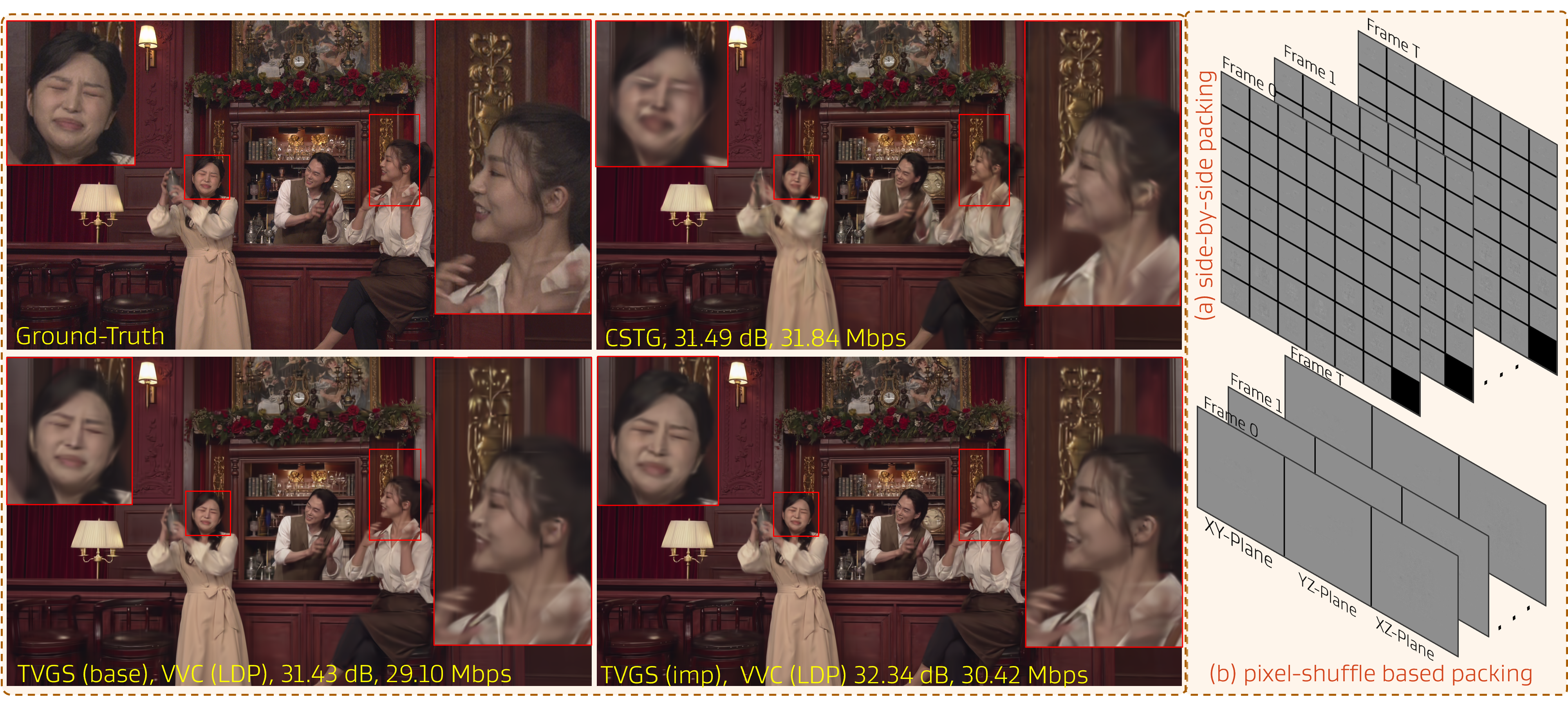}
\caption{\label{fig:viscomp} (left) Visual comparison of rendered view generated by various methods at similar bitrate. (right) An example of ``side-by-side" and ``pixel-shuffle" based triplane packing.}
\end{figure*}

\begin{figure*}[t]
\centering
\includegraphics[width=0.95\textwidth]{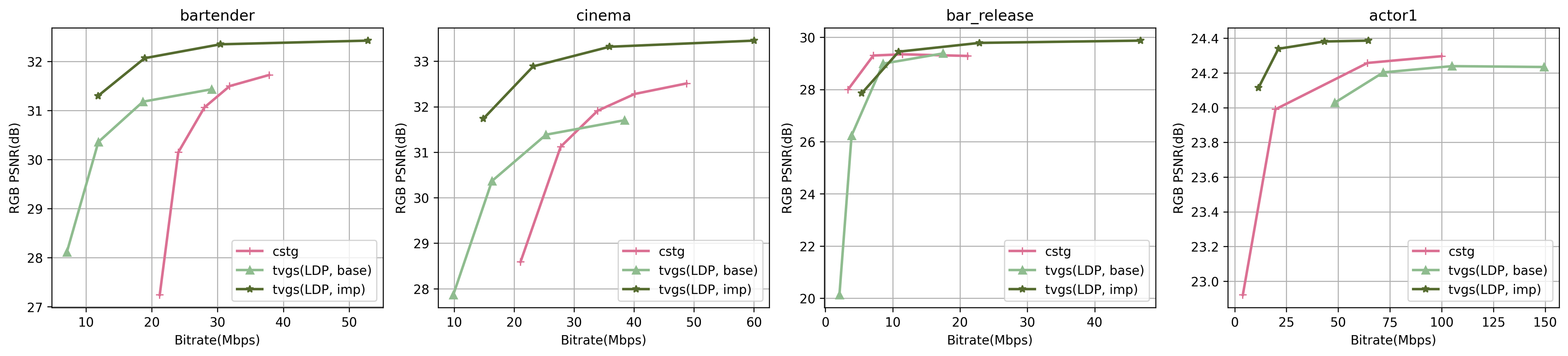}
\caption{\label{fig:rdplots}Rate–Distortion (RD) performance. Here, the rate is presented in mega-bits-per-second (Mbps) while PSNR is computed in RGB domain.}
\end{figure*}


\section{Compression}
\label{sec:comptvgs}

\subsection{Anchor Prediction for Improved Compression}
\label{ssec:subanchpred}
At each AMP segment, the ``anchor-moving" introduced in section \ref{sec:ancmovtvgs}, re-uses anchor points from previous AMP segment and displaces a small subset of anchor points associated to a moving objects in a scene while keeping rest of the anchor points unchanged. Therefore, rather than coding anchor points for each AMP segment independently using octree, we propose an anchor prediction strategy using binary mask to recover valid anchor points from previous AMP segment and code displaced points using octree. The binary-mask can be further entropy coded using any coding tool of choice while octree coding follows procedure explained in section \ref{ssec:subcompacttvgs}.  

The anchor points from the first AMP segment of an ARP is coded using octree while the rest of the AMP segments follows coding using anchor-prediction strategy. Let, $A_m$ and $A_{m-1}$ be the anchor points from the current and the previous AMP segment. First, the anchor points from both the AMP segments are Morton sorted. Then, the anchor point in the current AMP, $A_m$, is split into static anchor point $A_m^{s} \in A_{m-1}$ and displaced anchor points $A_m^{d} \notin A_{m-1}$ such that $A_m = A_m^{s} \cup A_m^{d}$. This splitting can be achieved by simply matching anchor points $A_m$ with $A_{m-1}$. Next, the static anchor points $A_m^{s}$ is replaced with binary-mask $I_m \in 0,1^{N_{m-1}}$ where $N_{m-1}$ is number of anchor points $A_{m-1}$.   

\subsection{Pixel-Shuffle based Feature-plane YUV Packing }
\label{ssec:subanchpred}
TVGS, as explained in subsection \ref{ssec:subcompacttvgs}, performs side-by-side packing of $n_p = 2\times3\times c$ feature planes into the luma (Y) channel of a YUV picture, as shown in Fig \ref{fig:viscomp}(right)(a). Anchor point projection typically results in relatively sparse feature planes. This sparsity often leads to the use of empty pixels for feature prediction in intra-mode 2D video coding, producing suboptimal compression performance. To address this issue, pixel-shuffle \cite{shi2016real} based feature plane packing is proposed as an improvement over side-by-side packing. The pixel-shuffle operation rearranges co-located features along the channel dimension into local spatial patches, which enables better intra-prediction while simultaneously improving inter-prediction by temporally co-locating patches, thereby improving overall coding gain.

With this new approach, the corresponding sides of the displacement and attribute triplanes are first concatenated as $M_{XY} = \text{cat}(M_{XY}^d, M_{XY}^a)$, $M_{YZ} = \text{cat}(M_{YZ}^d, M_{YZ}^a)$, and $M_{XZ} = \text{cat}(M_{XZ}^d, M_{XZ}^a)$ along the channel dimension. The concatenated feature planes of shape $(2c, h, w)$ are then pixel-shuffled to transform into $(g, bh, bw)$, where co-located features along the $2c$ channels are reshaped into $g$ patches of local $b\times b$ spatial neighborhood blocks. Note that for pixel-shuffle-based packing to be valid, the square root of the concatenated channel size $2c$ must be a positive integer, i.e., $\sqrt{2c} \in \mathbb{Z}^+$. Given channel size $c$ and pixel-shuffle block size $b$, the total number of transformed feature planes is calculated as $n_p = 3g = 3 \times (2c/b^2)$. An example of pixel-shuffle-based feature plane packing with $c=8$ and $b=4$ is shown in Fig. \ref{fig:viscomp}(right)(b). In the figure, we observe that $n_p=3 \times (2\times8/4^2) = 3$ transformed feature planes are packed side-by-side. 

\section{Experiments}
\label{sec:exptvgs}

\textbf{Dataset:} We evaluate improved TVGS on four dynamic sequences from three datasets. From the MPEG \cite{mpeggsc_july25} dataset, we select \textit{Bartender} and \textit{Cinema} (21 views, $1920 \times 1080$), using 64 frames starting at frame 50 and 235. From SelfCap \cite{xu2024longvolcap}, we use \textit{bar\_release} (18 views, $2110 \times 3760$), downscaled to half-resolution, and from the ENeRF outdoor \cite{lin2022enerf} dataset, we select \textit{actor1} (18 views, $1080 \times 1920$). For these latter two sequences, we evaluate 64 frames starting at frame 0. For all datasets, we use the $9^{\text{th}}$ and $11^{\text{th}}$ views as test views and the rest as training views. 

\noindent \textbf{Implementation Details:} We train improved TVGS on \textit{Bartender}, \textit{Cinema} and \textit{actor1} with the voxel size of $\epsilon=0.005$ and on \textit{bar\_release} with $\epsilon=0.001$. The triplane dimensions is set to $(c, h, w)=(8, 512, 512)$, the window size to $\omega=16$, AMP size to $S_{AMP}=4$, and AAP size to $S_{AAP}=8$. Since we include a total of 64 frames for evaluation, we set the ARP size to $S_{ARP}=64$. Note that the ARP size can be set to an arbitrarily large value, for example, 256. We also enable position encoding $pe_v$ on all MLPs associated with the attribute triplane. Finally, we train improved TVGS on the MPEG, SelfCap, and ENeRF datasets at $\lambda_{rate} = 10^{-3}$, $\lambda_{rate} = 10^{-2}$, and $\lambda_{rate} = 5 \times 10^{-3}$, respectively, while fixing $\lambda_{SSIM}=0.2$, $\lambda_{vol}=0.01$ and $\lambda_{tc} = 10^{-2}$. For further details on the final loss, please refer to \cite{tvgs_icnc2026}.

\noindent \textbf{2D Coding Configurations:} In this work, we utilize the VVC reference software (VTM-23.0) to compress YUV triplane videos at $QP \in \{7, 12, 17, 22\}$ under low-delay P (LDP) coding conditions to achieve various rate-distortion (RD) trade-offs. The VTM software is configured with $\textit{qpoffset}=0$, and all in-loop filters and temporal filters are disabled.

\noindent \textbf{Result Discussion:} The improved TVGS (\textit{tvgs(imp)}) is compared with the baseline (\textit{tvgs(base)}) \cite{tvgs_icnc2026} and CSTG \cite{cstg}. The rate-distortion (RD) curves for these methods across four sequences are shown in Fig. \ref{fig:rdplots}. CSTG is trained using the default settings from \cite{cstg}, while \textit{tvgs(base)} is trained as described in \cite{tvgs_icnc2026}. The results show that the RD performance of \textit{tvgs(base)} is close to that of \textit{tvgs(imp)} on sequences with small motion, such as \textit{bar\_release}, but the gap increases on rest of the sequences, which exhibits large motion. While \textit{tvgs(base)} struggles to match CSTG on many sequences, \textit{tvgs(imp)} consistently outperforms CSTG across all of them.

A visual comparison of novel rendered views from above methods on the \textit{Bartender} sequence at similar bitrates is presented in Fig. \ref{fig:viscomp}(left). The results show that, at comparable bitrates, \textit{tvgs(base)} produces significantly sharper foreground objects with less distortion than CSTG, though it still struggles with detail preservation in the background. Notably, CSTG exhibits severe rendering artifacts and blurriness, particularly in regions such as the faces and hands of the women. In contrast, the proposed method \textit{tvgs(imp)} produces views with fewer distortions and enhanced detail in both foreground and background regions, including the woman’s face, hands, and the metal statue shown in the figure, outperforming the other methods.



\begin{table}[htp]
\centering

\caption{\label{tab:ablanchpred} Comparison of bitrates (Mbps) for anchor points with and without Anchor-Prediction at $\lambda_{rate}=10^{-3}$.}
\footnotesize
\setlength{\tabcolsep}{4pt}  
\renewcommand{\arraystretch}{1.2}
\begin{tabular}{c|c|c|c|c}
\hline
\textbf{dataset} & \textbf{voxel-size} & \textbf{avg. points} & \textbf{w/ prediction} & \textbf{w/o prediction} \\
\hline
Bartender   & 0.005      & 92673.93      & 0.848    & 1.395 \\
\hline
Cinema      & 0.005      & 96436.75      & 0.938    & 1.579 \\
\hline
Bar\_release & 0.001      & 171917.81      & 2.022    & 4.888 \\
\hline
Actor1      & 0.005      & 587,092.75    & 4.114    & 11.532 \\
\hline
\end{tabular}
\end{table}

\begin{table}[h]
\centering
\caption{\label{tab:ilvcomp} BD-Rate (RGB) performance of ``pixel-shuffle" against ``side-by-side" based feature-plane packing approach.}
\setlength{\tabcolsep}{4pt}
\renewcommand{\arraystretch}{1.2}
\begin{tabular}{c|c|c}
\hline
Dataset &  BD-PSNR(dB), LDP &  BD-PSNR(dB), RA \\
\hline
Bartender       & -17.11 & -17.73 \\
\hline
Cinema          & -16.08 & -16.92 \\
\hline
Bar\_release    & -11.32 & -14.35 \\
\hline
Actor1          & -11.19 & -6.53 \\
\hline
\end{tabular}
\end{table}


\noindent \textbf{Ablation Studies:} We also present an ablation study on the benefit of ``anchor prediction" compared to the ``octree-only" coding method in Table \ref{tab:ablanchpred}. The results demonstrate that when ``anchor prediction" is enabled ($4^{th} column$), there is approximately a 40\% bitrate reduction compared to the ``octree-only" method ($5^{th} column$) for transmitting anchor points on the MPEG datasets. Similarly, for ``bar\_release" and ``actor1" sequences, the bitrate reduction is approximately 60\%. Moreover, ``anchor prediction" is computationally efficient, as it does not require constructing a full octree for all anchor points in subsequent AMP segments. 

We also present an ablation study comparing the \textit{BD-Rate} performance between ``side-by-side'' and ``pixel-shuffle'' based feature-plane packing methods in Table \ref{tab:ilvcomp}. The results are presented for a ``pixel-shuffle'' block size of $b=4$. From the table, we observe that the ``pixel-shuffle'' based approach achieves a significant bitrate reduction of approximately $\sim 17\%$ in both LDP and RA coding modes on the MPEG dataset, $\sim 11\%$ \& $\sim 14\%$ in LDP and RA coding modes, respectively, on \textit{bar\_release}, and $\sim 11\%$ \& $\sim 6\%$, respectively, on \textit{actor1}, compared to the ``side-by-side'' based approach.
With the ``pixel-shuffle'' based feature-plane packing, at smaller \textit{QP} values we observe only a reduction in the bitrate; however, at larger \textit{QP} values, we observe not only a reduction in the bitrate but also an improvement in quality.

\section{Conclusion}
\label{sec:contvgs}

This work presents three key enhancements to the baseline TVGS framework for dynamic 3D scene compression: (1) anchor moving, which enables a sparse set of anchor points to adaptively track temporal motion in dynamic scenes; (2) anchor prediction, which exploits temporal redundancy to achieve approximately $\sim40\%$ to $\sim60\%$ bitrate reduction in anchor point transmission; and (3) pixel-shuffle based feature-plane packing, which better leverages spatial and temporal correlations for improved 2D video coding performance, yielding approximately $\sim6\%$  to $\sim17\%$ additional bitrate savings. Experimental results on MPEG, SelfCap and ENeRF datasets demonstrate that our improved TVGS significantly outperforms both the original baseline and state-of-the-art methods across all bitrate ranges while maintaining superior visual quality and computational efficiency.


\bibliographystyle{IEEEtran}
\bibliography{IEEEref}

\end{document}